\documentclass[letterpaper, 10 pt, conference]{ieeeconf}  

\IEEEoverridecommandlockouts                              

\usepackage{booktabs} 
\usepackage{amsmath}
\usepackage{amssymb}  
\usepackage[dvipsnames]{xcolor}
\usepackage{graphicx}
\usepackage{multirow}
\usepackage{makecell}
\usepackage{siunitx}
\makeatletter
\long\def\@makecaption#1#2{%
\ifx\@captype\@IEEEtablestring%
\setbox\@tempboxa\hbox{\footnotesize #1.~~ #2}%
\ifdim \wd\@tempboxa >\hsize%
\setbox\@tempboxa\hbox{\footnotesize #1.~~ }%
\parbox[t]{\hsize}{\footnotesize \noindent\unhbox\@tempboxa#2}%
\else%
\hbox to\hsize{\footnotesize\hfil\box\@tempboxa\hfil}%
\fi%
\@IEEEtablecaptionsepspace%
\else
\@IEEEfigurecaptionsepspace%
\setbox\@tempboxa\hbox{\footnotesize #1.~~ #2}%
\ifdim \wd\@tempboxa >\hsize%
\setbox\@tempboxa\hbox{\footnotesize #1.~~ }%
\parbox[t]{\hsize}{\footnotesize \noindent\unhbox\@tempboxa#2}%
\else%
\ifcenterfigcaptions \hbox to\hsize{\footnotesize\hfil\box\@tempboxa\hfil}%
\else \hbox to\hsize{\footnotesize\box\@tempboxa\hfil}%
\fi\fi\fi}
\makeatother
\usepackage{cite}
\usepackage{url}

\usepackage[colorinlistoftodos]{todonotes} 
\usepackage{xspace}

\newcommand{\racketLatency}{8 ms}
\newcommand{\datasetsize}{$55,000$}
\newcommand{\cone}{\raisebox{.5pt}{\textcircled{\raisebox{-.9pt} {1}}}}
\newcommand{\ctwo}{\raisebox{.5pt}{\textcircled{\raisebox{-.9pt} {2}}}}
\newcommand{\cthree}{\raisebox{.5pt}{\textcircled{\raisebox{-.9pt} {3}}}}
\newcommand{\cfour}{\raisebox{.5pt}{\textcircled{\raisebox{-.9pt} {4}}}}

\usepackage[acronym]{glossaries}

\newcommand{\newpsacronym}[3]{%
  \newacronym{#1}{#2}{#3}%
  \expandafter\newcommand\csname #1\endcsname{\gls{#1}\xspace}%
}
\newcommand{\datasetacr}{PETTS-55K}
\newpsacronym{datasetname}{\datasetacr}{Professional and Elite Table Tennis Shots 55K}
\DeclareMathOperator\MSE{MSE}

\newif\ifarxiv
\arxivtrue   

\ifarxiv
  \newcommand{\revA}[1]{{\color{black} #1}}
\else
  \newcommand{\revA}[1]{{\color{RoyalBlue} #1}}
\fi

\title{\LARGE \bf
\datasetacr : A Fine-Grained Elite-Gameplay Dataset and Anticipation Framework Towards Professional-Level Robot Table Tennis
}

\author{
\ifarxiv
    Naoya Takahashi$^{1*}$\thanks{$^{*}$Corresponding author: {\tt\small Naoya.Takahashi@sony.com}},
    Yamen Saraiji$^{2}$,
    Yin Bi$^{1}$,
    Christian Conti$^{2}$,
    Etienne Walther$^{1}$,
    Hamdi Sahloul$^{1}$,
    Peter D\"urr$^{2}$ \\
    $^{1}$Sony AI, Z\"urich, Switzerland, $^{2}$Sony AI, Tokyo, Japan
\else
    Anonymous Authors
\fi
}

\begin{document}

\maketitle
\thispagestyle{empty}
\pagestyle{empty}

\begin{abstract}
High-speed human-robot interaction demands perception, prediction, and action within fractions of a second. Robot table tennis exemplifies this challenge: with the time between consecutive shots often under $500$ ms in professional games, anticipating the opponent's shot before racket-ball contact is critical for pre-positioning and stroke preparation. Existing anticipation approaches rely on coarse observations such as player keypoints from low-resolution or single-camera video, and either omit ball spin or infer it from noisy trajectories, discarding fine-grained cues such as racket orientation that expert players routinely exploit. We propose a real-time pre-shot prediction framework that leverages rich, multi-modal game-state representations~--- including racket position and orientation, ball position and spin, and player pose~--- to predict the post-contact ball state in 3D space and time-to-contact. 
To enable this, we introduce a markerless racket pose estimation pipeline based on a CNN combining keypoint detection with gradient-based orientation fitting, achieving $3.2^\circ$ orientation accuracy at $100$ Hz.
Our prediction \revA{framework achieves $0.94$ m/s and $4.8^\circ$} accuracy in predicting the opponent's shot velocity $200$ ms before racket contact \revA{with real-time inputs, and $1.40$ m/s and $5.0^\circ$ for players unseen in training, cleanly} outperforming prior approaches.
We further present a large-scale table tennis dataset of over \datasetsize~shots from games of \revA{$38$} professional and elite players, captured with $6$--$15$ synchronized cameras and providing $3$ mm ball localization, direct spin measurements, $6$DoF racket pose, and player pose at $100$--$200$ fps. 
To our knowledge, this is the first large-scale dataset of \revA{elite and professional games with spin, 6DoF racket pose, and player pose}, and will be made publicly available for a broader range of research such as physics modeling, game analysis, player behavior modeling, and human motion modeling.
\end{abstract}


\section{Introduction}
High-speed human-robot interaction is essential for many time-critical tasks, \revA{such as} manufacturing or rescue robotics.
Robot table tennis has long been regarded as a challenging benchmark for such interaction~\cite{Billingsley1983, Zhikun2017, buchler2022learning, tebbe2021sample, d2024achieving, su2025Hitter,Ren2026smash, Durr2026ace}, requiring a robot to perceive, predict, and respond to a highly dynamic opponent in real time. In professional-level play, the average time between consecutive shots is approximately half a second, leaving an extremely narrow window for perception, planning, and execution. Relying solely on robot hardware agility to address the short reaction time can be very expensive, inefficient, or unsafe. Within this constraint, \textit{anticipation} — the ability to predict the opponent's next shot before it is executed — plays a critical role in enabling a player or robot to pre-position itself and prepare an appropriate return stroke.

Existing anticipation approaches~\cite{etaat2025lattemv, Zhikun2017, Zhikun2011} rely on coarse observations such as player keypoints from low-resolution or single-camera video, and either omit ball spin or infer it from noisy trajectories. Fine-grained cues such as racket orientation, which directly encodes the intended ball direction and spin and is routinely exploited by expert players \cite{Tang2021perceptual}, are thus discarded. Since spin is a primary determinant of post-contact ball behavior at the expert level, its accurate measurement is also indispensable for reliable prediction.

\begin{figure}
    \centering
    \includegraphics[width=0.86\linewidth]{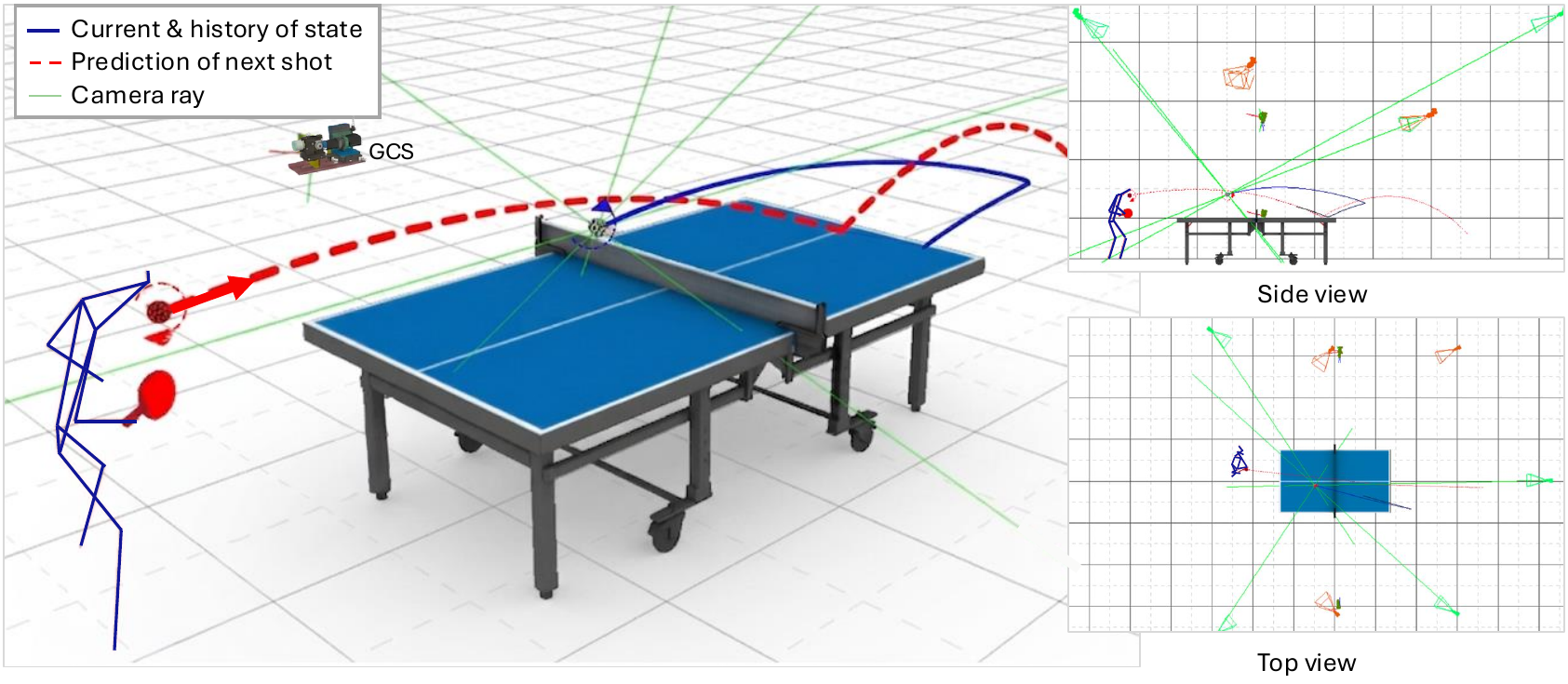}
    \caption{Overview of the framework. Our model predicts the opponent's future shot (red) given the fine-grained game state including ball positions, spin, 6DoF racket pose, and player pose (blue). Accurate fine-grained data is obtained by $6$--$15$ cameras covering \revA{a} large volume of the court. The spin is directly measured using three \revA{Gaze Control Systems (GCSs)} \cite{Hu2026gcs}.}
    \label{fig:overview}
\end{figure}

To address these limitations, we propose a fine-grained pre-shot prediction framework that takes as input the racket position and orientation, ball position and angular velocity, and player pose, and predicts the full post-contact ball state together with the time-to-contact.
Enabling such fine-grained models requires a dataset capturing gameplay of elite\footnote{defined here as competitive athletes with over ten years of intensive training.} or \revA{professional players} with high measurement fidelity across all modalities. Existing datasets either reconstruct trajectories from monocular/stereo video — introducing large localization errors and rarely providing spin or racket orientation — or achieve high accuracy only in confined lab settings with sub-expert players (Table~\ref{tab:dataset}). We resolve this trade-off with a novel dataset of elite and professional matches recorded by 6–15 synchronized cameras covering \revA{a large court volume}, providing 3 mm ball localization at 200 Hz, direct spin \revA{measurements~\cite{Gossard2023SpinDOE, Hu2026gcs}}, player pose with 17 keypoints, and 6DoF racket pose\revA{.} Leveraging these data, we further propose a real-time markerless racket pose estimation method based on a CNN that operates on an unaltered racket, essential for fair gameplay against the robot.

The contributions of this work are:
\begin{itemize}
    \item A real-time pre-shot prediction model that leverages fine-grained game state — including racket orientation, player pose, and ball angular velocity — to outperform baselines relying on coarser features. The proposed model achieves \revA{$0.94$ m/s and $4.8^\circ$ accuracy in predicting the opponent's next shot velocity $200$ ms prior to racket contact for seen players and $1.40$ m/s and $5.0^\circ$ for unseen players}.

    \item A markerless racket pose estimation pipeline combining keypoint detection with gradient-based orientation fitting, achieving  median $3.2^\circ$ accuracy at $100$ Hz with \racketLatency{} latency.
    
    \item A large-scale dataset of over \datasetsize~shots from 10,000+ rallies of professional and elite players, with fine-grained multimodal \revA{measurements}. To our knowledge, it is the first such dataset \revA{with spin, 6DoF racket pose, and player pose}, and it will be made publicly available to support broader research including physics modeling, tactics learning, and human behavior modeling.
\end{itemize}

\section{Related work}

\begin{table*}
    \centering
    \caption{Comparison of table tennis datasets that contain 3D information of the game. ($\triangle$) indicates the value is inferred from \revA{a} monocular camera.}
    \begin{tabular}{ccccccccccc}
    \toprule
        \multirow{2}{*}{Dataset} & \multicolumn{2}{c}{Ball} & \multicolumn{2}{c}{Racket} & \multirow{2}{*}{\makecell{Player \\pose}} & \multirow{2}{*}{\makecell{Elite-level \\game}} & \multirow{2}{*}{\# Cameras} & \multirow{2}{*}{\makecell{Sampling-rate \\~[Hz]}} &\multirow{2}{*}{\makecell{Size}}\\
        
        & Position & Spin  & Position  & Orientation &  &  &  & \\
        \midrule
         LATTE-MV \cite{etaat2025lattemv} & ($\triangle$) &  & ($\triangle$) &  & ($\triangle$) & \checkmark & 1 & 30 & 73,222 shots\\
         TTHQ \cite{Kienzle2026Uplift} & ($\triangle$) & ($\triangle$) & ($\triangle$) &  &  & \checkmark & 1 & 25-60  & \revA{$\sim$}870 shots\\
         \midrule
         SpinDOE \cite{Gossard2023SpinDOE} & \checkmark & \checkmark  &  &  &  &  & 2 & 145 & 200 throws\\
         TT3D\cite{gossard2025tt3d} & \checkmark &  & & & & & $>2$ & 200 & 130 shots\\

      \midrule
         \datasetacr~(Ours) & \checkmark & \checkmark & \checkmark & \checkmark & \checkmark & \checkmark & 6-15 & \makecell{200 (ball)\\ 100 (racket\&player)} & \datasetsize+ shots\\
     \bottomrule
    \end{tabular}
    \label{tab:dataset}
\end{table*}

\subsection{Anticipation}
Although robot table tennis has been an active research domain for decades, relatively little work explores anticipation of the opponent's shot. Wang et al.~\cite{Zhikun2011} use Gaussian process regression (GPR) to map incomplete racket and ball observations to a predicted hitting-plane intersection. This is extended to a partially observable Markov decision process that infers a human opponent's intended target \cite{Zhikun2017}.
Wu and Koike~\cite{Wu2020FuturePong} predict the landing point of a serve before ball contact using a single RGB camera and an LSTM-based pose prediction network. Because the focus is on the serve, the ball state prior to contact is limited to a near-vertical toss without spin, considerably simplifying the problem. 
Rahmanian et al.~\cite{Rahmanian2023RoleOU} leverage model uncertainty to trigger earlier robot motion, but evaluate only in simulation.
LATTE-MV~\cite{etaat2025lattemv} predicts ball state and pose autoregressively with a Transformer trained on monocular video reconstructions, showing improved return rate offline via pre-positioning the robot end effector based on the prediction. 
Beyond table tennis, LSTM- and Transformer-based models have been applied to predict shot direction in tennis \cite{Shimizu2019tennis, Fernando2019} and stroke sequences in badminton \cite{Wang2022ShuttleNet}, however, only in 2D space and/or as discrete categorical outputs.

All these approaches rely on coarse game-state representations: low frame rates ($30$–$60$ Hz), omission of key variables (spin, racket pose, player pose), or noisy 3D reconstructions, and outputs are often categorical in 1D or 2D space~\cite{Zhikun2011, Zhikun2017,Shimizu2019tennis, Wang2022ShuttleNet}. Demonstrations frequently use amateur players whose shots exhibit lower spin, speed, and diversity than professional play~\cite{Zhikun2011,Zhikun2017,Wu2020FuturePong}. In contrast, our work targets professional-level complexity with real-time prediction of continuous 3D ball state from fine-grained ball, racket, and player states at 100 Hz.

\subsection{Table Tennis Datasets}
Table~\ref{tab:dataset} summarizes publicly available table tennis datasets that include 3D game-state information. LATTE-MV~\cite{etaat2025lattemv} and TTHQ~\cite{Kienzle2026Uplift} reconstruct 3D ball positions from monocular online video by leveraging table keypoints of known physical dimensions.
While this strategy enables large-scale data collection from broadcast footage, it inherits the fundamental limitations of monocular depth estimation: limited positional accuracy and the unavailability of ball spin or racket orientation. TT4D \cite{Rahmanian2026tt4d} extends this monocular reconstruction paradigm ~\cite{etaat2025lattemv,Kienzle2026Uplift,gossard2025tt3d} to a larger online-video corpus but shares the same accuracy limitations.
Multi-camera setups with calibrated cameras can achieve much higher 3D accuracy through triangulation.
TT3D~\cite{gossard2025tt3d} provides $130$ ball trajectories recorded with a multi-camera system. SpinDOE~\cite{Gossard2023SpinDOE} provides direct spin measurements by detecting a dot pattern marked on the ball surface, but the data come from a ball-throwing machine rather than real play. Schwarcz et al. \cite{Schwarcz2019spin} describe a proprietary dataset in which only a coarse three-class spin label is inferred from trajectories captured by a stereo camera. 

Our dataset is the first large-scale collection of elite and professional match play to provide accurate 3D ball position and spin, 6DoF racket pose, and player pose together, captured with a synchronized multi-camera system of $6$--$15$ cameras.

\subsection{Racket pose estimation}
Accurate racket pose recognition is essential for anticipating shot outcomes in table tennis \cite{Tang2021perceptual}. Early work by Wang et al.~\cite{Zhikun2011} employed conditional random fields to segment and localize the racket from three overhead cameras\revA{,} recovering coarse position and orientation at 60 Hz.
Recent 6DoF pose estimation follows two paradigms. Indirect methods detect 2D keypoints or establish 2D-3D correspondences and solve the pose via PnP or Kabsch algorithms with RANSAC~\cite{Peng2019PVNet,Tekin2018YOLO6D}\revA{; although accurate, these multi-stage pipelines incur latency from sequential processing.}
Direct end-to-end regression methods such as GDRNPP~\cite{Liu2025GDRNPP} and FoundationPose~\cite{Wen2024FoundationPose} achieve state-of-the-art accuracy on BOP benchmarks but target static scenes and do not meet real-time constraints.
Single-stage keypoint detectors such as YOLOv8-Pose ~\cite{Jocher2023YOLOv8} and EfficientPose~\cite{Bukschat2020EfficientPose} offer favorable speed-accuracy tradeoffs, but monocular methods cannot resolve the full orientation of a near-planar object like a racket.

Building \revA{on} previous work, our method combines a lightweight TensorRT-accelerated keypoint detector based on YOLOv8-Pose with multi-view triangulation and gradient-based orientation fitting, achieving full 6DoF markerless racket pose estimation within \racketLatency{} end-to-end---well within the latency budget required for anticipatory robot control at 100 Hz.


\section{Pre-shot prediction}
The goal of the pre-shot prediction model is to predict, in real time and prior to the opponent's racket-ball contact, the post-contact ball state $s^{\mathrm{prc}}=(x^{\mathrm{prc}},v^{\mathrm{prc}},\omega^{\mathrm{prc}})$ and the time-to-contact $t_C$, where $x^{\mathrm{prc}},v^{\mathrm{prc}},\omega^{\mathrm{prc}}\in\mathbb{R}^3$ denote the ball position, velocity, and angular velocity immediately after racket contact.
\subsection{Network architecture}
\label{sec:net_arch}
\begin{figure}
    \centering
    \includegraphics[width=0.64\linewidth]{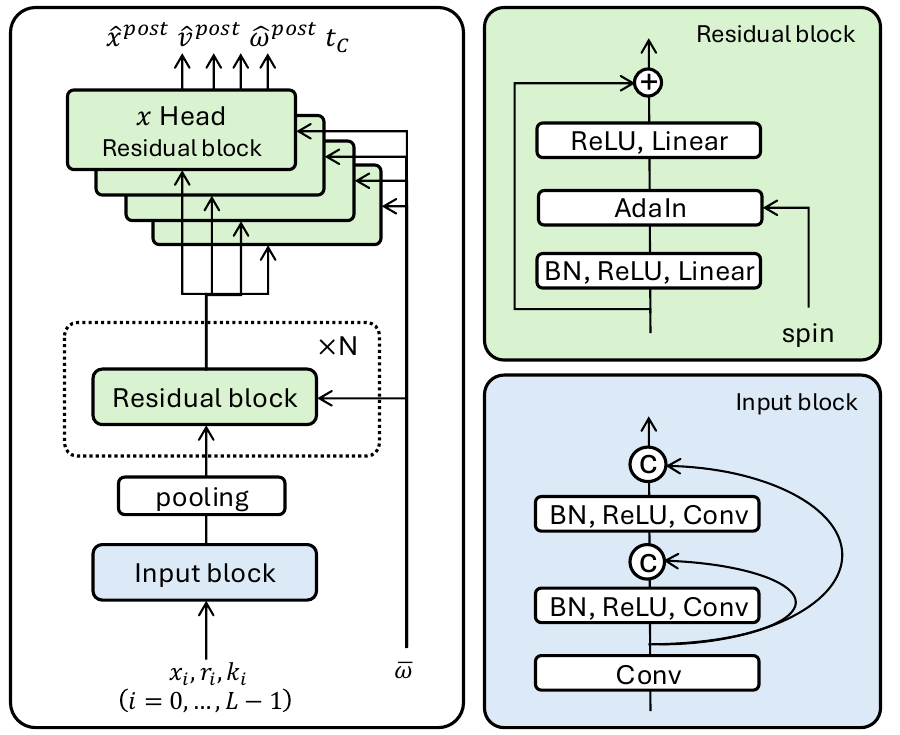}
    \caption{Network architecture of the proposed pre-shot prediction model.}
    \label{fig:net_arch}
\end{figure}

To enable real-time prediction with low latency and high frequency, we design a compact CNN architecture as shown in \revA{Fig.~\ref{fig:net_arch}}.
Specifically, the model $f$ takes as input a sequence of ball observations $b_{0:L-1}=(x_0, \omega_0, \dots, x_{L-1}, \omega_{L-1})$, racket states $r_{0:L-1} = (p_0, \phi_0, \dots,p_{L-1}, \phi_{L-1})$, and player keypoints $k_{0:L-1}\in\mathbb{R}^{K\times3\times L}$ with context length $L$ and predicts the post-contact states as
\begin{equation}
    \hat{s}^{\mathrm{prc}},\hat{t}_C = f(b_{0:L-1}, r_{0:L-1}, k_{0:L-1}),
\end{equation}
where $K$ denotes the number of keypoints, $p_i\in\mathbb{R}^3$ and $\phi_i\in\mathbb{R}^\gamma$ denote the position and orientation of the racket at time $i$, respectively. 
We adopt the 6D continuous rotation representation \cite{Zhou2019rotation}, which parametrizes orientation by two orthogonal unit vectors aligned with the racket's face normal and handle axis.
We observed that all these inputs provide complementary information and contribute to improved performance (Sec.~\revA{\ref{sec:comparison}}), validating the importance of fine-grained information usage. 
The sequence of ball positions, racket states, and player keypoints are first processed by the input block consisting of 1D convolution layers of kernel size 2 and skip connections, which provides direct access to both shallow input features and deeper representations. This block learns to denoise the input sequence and extract an implicit representation of the ball and racket dynamics. The residual blocks take the pooled representation as input and map \revA{it} to the target post-racket-contact ball state. The residual blocks consist of two parts: $N$ shared blocks and heads dedicated to predicting position $\hat x^{\mathrm{prc}}$, velocity $\hat v^{\mathrm{prc}}$, angular velocity $\hat \omega^{\mathrm{prc}}$, and time until contact $\hat t_C$. 
\revA{Since ball spin is nearly constant in flight \cite{Gossard2023SpinDOE}, we aggregate spin measured since the previous shot up to the current frame: among the last 30 valid samples, we discard those deviating from their component-wise median by $>$30\% in magnitude or $>$20$^\circ$ in axis, and feed the mean of the rest ($\bar\omega$) via adaptive instance norm (AdaIN) \cite{Huang2017Adain}.} The network is exported to TensorRT for real-time execution. Due to the compact design, the runtime latency is $0.48$ ms on \revA{an} NVIDIA RTX A5000, demonstrating high efficiency.

\subsection{Training}
During training, we randomly sample the ball sequence of window length $L$ at $t_C\in[0, 400]$ ms before the racket contact and feed it to the network. 
A combination of MSE and L1 losses is used across the prediction heads, weighted by $\alpha_i$ as
\begin{equation}
    \mathcal{L}\!=\!\!\!\sum_{j\in \{x, v\}}\!\!\!\alpha_j \MSE(\hat{s}^{\mathrm{prc}}_j\!, s^{\mathrm{prc}}_j) +\!\!\!\sum_{k\in \{\omega, t_C\}}\!\!\!\alpha_k \|\hat{s}^{\mathrm{prc}}_k \!-\! s^{\mathrm{prc}}_k\|_1.
\end{equation}
The target post-racket-contact ball \revA{position $x^{\mathrm{prc}}$ and velocity $v^{\mathrm{prc}}$ are} obtained by applying an extended Kalman smoother with a ball physics model \cite{Conti2026physics} on each segment of the measured free-flight trajectory (between consecutive contacts on the table or racket) to obtain physically plausible ball states including velocity.

\section{\datasetacr~Dataset}
We introduce the \datasetname~dataset, a large-scale collection of over \datasetsize~shots captured from games of professional and elite players on three large courts. The dataset provides accurate 3D ball and racket positions, 6DoF racket orientation, ball angular velocity (spin), and full-body player pose.
\subsection{Data collection setup}
\label{sec:datacollection}
\textbf{Camera setup}: We recorded gameplay of elite and professional players across three environments with increasing court size and camera coverage, summarized in Table \ref{tab:data_spec}. In all setups, cameras are rigidly mounted on overhead truss structures surrounding the court, hardware-synchronized, and operated at 200 Hz with global shutter and $1440\times1080~\si{pixel}$ resolution\revA{; all sensors share a common hardware clock}. Camera intrinsics and extrinsics are calibrated \revA{with an} AprilGrid target using Kalibr\revA{, with camera, VIVE, and table frames aligned (camera-to-table via a rigid ball jig on the table corners)}. \revA{Triangulated 3D ball position achieves $1.58\pm0.74$~mm error (mean $\pm$ std) against a center jig at net height and 3~mm mean error across the table against an AprilTag-mounted ball}.

\textbf{Spin measurement}: We use SpinDOE \cite{Gossard2023SpinDOE} in \textit{Setup A} and \textit{Setup B} with a marked ball, while three GCSs \cite{Hu2026gcs} are used in \textit{Setup C} to measure the spin of an unmarked ball\revA{; magnitude/axis errors are $<$1\%/$2.4^\circ$ and 1.2\%/$1.5^\circ$, respectively (verified via a ball spinner~\cite{Gossard2023SpinDOE, Hu2026gcs})}.

\textbf{6DoF racket pose}: To obtain ground-truth racket orientation for training and evaluation of the image-based racket pose estimation method, we rigidly mount an HTC VIVE tracker 3.0 on the end of the racket handle in \textit{Setup A} and \textit{Setup B}. The tracker provides a 6DoF pose at 80--100 Hz with \revA{sub-millimeter positional and sub-degree orientational static accuracy} via external base station tracking \cite{Canaviri2023}. A rigid-body calibration procedure maps the tracker coordinate frame to the racket face frame. This ground truth is used \revA{to supervise our markerless estimator and as the predictor's racket input in \textit{Setup A}}. In \revA{\textit{Setup C} games, players use unaltered rackets for full competitive play, and} only the trained markerless racket pose estimator (Sec. \ref{sec:racket_pose}) is used\revA{, evaluated against VIVE on a separate \textit{Setup C} demo session and 21 \textit{Setup B} games (Sec.~\ref{sec:racket_eval}).}

\textbf{Player pose estimation}: To recover 3D player skeletal poses at 200 Hz, we apply multi-view 2D pose estimation with triangulation. The 2D poses, formatted as 17 COCO keypoints, are extracted using the YOLO11-pose model \cite{yolo11_ultralytics}. Coverage of the player's side of the court is achieved using six cameras in \textit{Setups A} and \textit{B}, and four cameras in \textit{Setup C}.

\textbf{Player information}: We invited in total \revA{38} elite or professional players who have over ten years of intensive training experience to play competitive games. In \textit{Setup A}, six elite male players played $139$ games. In \textit{\revA{Setup} B}, \revA{eight} male and one female elite players played $53$ games. In \textit{\revA{Setup} C}, five male and six female professional players, as well as \revA{eight} male and \revA{eight} female elite players, played $462$ games against the robot that demonstrates competitive performance against elite and professional players \cite{Durr2026ace}. 
Note that \revA{four} players in \textit{Setup B} and \textit{C} overlap. Informed consent was obtained from all the players.

\textbf{Annotation}: Rally boundaries and ball contact events (with the racket, table, and net) are first annotated automatically by detecting abrupt changes in ball velocity. These annotations are then manually verified and corrected to remove false positives, false negatives, and temporal misalignments.

\ifarxiv
\revA{\textbf{Data release}: The dataset will be released upon publication under CC BY-NC 4.0 with format docs, loading scripts, and the Sec.~\ref{sec:abration} player-disjoint split.}
\fi

\begin{table}
    \centering
    \caption{Summary of the three recording setups used to collect the \datasetname~dataset.}
    \label{tab:data_spec}
    \setlength{\tabcolsep}{4pt}
    \begin{tabular}{cccccc}
    \toprule
        Setup & \# Games & \# Players & \# Cameras & Court size [m] &  Spin \\
        \midrule
         \textit{ A} & 139 & 6 & 6 & $5\times8\times2.7$ & \cite{Gossard2023SpinDOE}\\
         \textit{ B} & 53 & \revA{9} & 14 & $6\times12\times3$ & \cite{Gossard2023SpinDOE}\\
         \textit{ C} & 462 & \revA{27} & 12+3GCS & $7\times12\times5$ & \cite{Hu2026gcs}\\
    \bottomrule
    \end{tabular}
\end{table}

\begin{figure}
    \centering
    \includegraphics[width=0.85\linewidth]{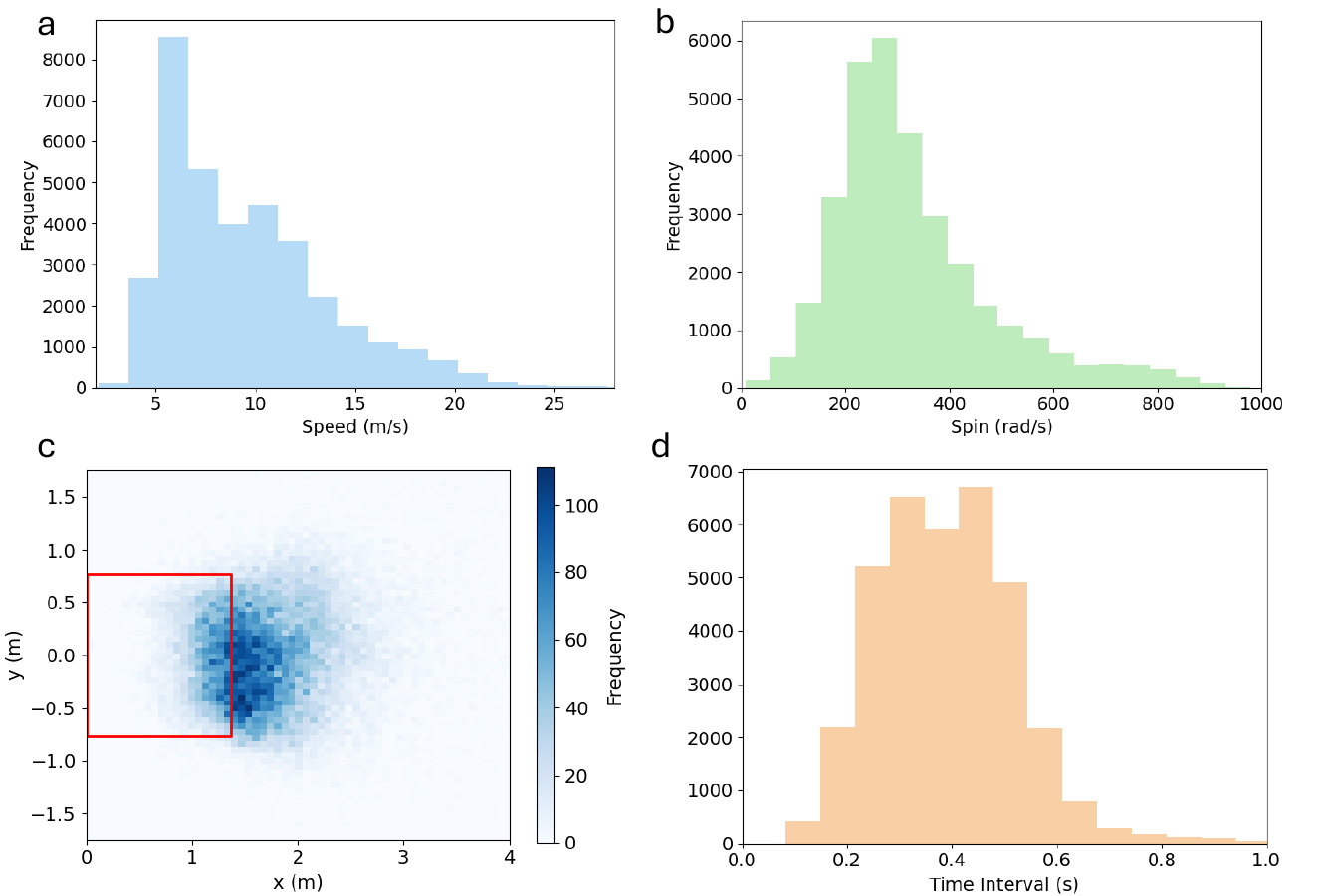}
    \caption{\textbf{a.} Histogram of shot speed. \textbf{b.} Histogram of shot spin magnitude. \textbf{c.} 2D histogram of shot position. Shots in $x<0$ are projected to $x>0$. Red box shows the table. \textbf{d.} Histogram of time duration from racket contact to table contact.}
    \label{fig:data_stats}
\end{figure}

\subsection{Data statistics}
We analyze the statistics of the \datasetname~dataset. Fig.~\ref{fig:data_stats} shows that it contains wide ranges of shot speed, spin, and shot position, covering shot speeds up to 30.6 m/s, spin magnitudes up to 978 rad/s, and shot positions up to 5.6 m from the table center. The dataset contains 666 extremely high-speed shots ($>$20 m/s) and 2,186 high-spin shots ($>$600 rad/s). The time from the racket contact to the table bounce ranges from 0.08 to 1.4 s, with an average of 0.39 s. These statistics illustrate that \datasetname~indeed covers a wide range of shots representative of professional games \cite{ball_stats, Tamaki2025serve}.


\section{Racket pose estimation from images}
\label{sec:racket_pose}
We propose a markerless, multi-view racket pose estimation pipeline that recovers full 6DoF pose (position and orientation) of the racket in real time without physical modifications to the equipment. The pipeline comprises four stages: (1) keypoint detection using a CNN, (2) multi-view triangulation for 3D position recovery, (3) gradient-based orientation fitting using reprojection error minimization, and (4) temporal filtering for position using an Extended Kalman Filter (EKF), and for orientation using a Multiplicative Extended Kalman Filter (MEKF). For the EKF, we model the racket's linear motion using a constant-velocity assumption:
\begin{equation}
\begin{bmatrix} 
\mathbf{p}_k \\ 
\mathbf{v}_k 
\end{bmatrix} = 
\begin{bmatrix} 
\mathbf{I}_{3\times3} & \Delta t \mathbf{I}_{3\times3} \\ 
\mathbf{0}_{3\times3} & \mathbf{I}_{3\times3} 
\end{bmatrix} 
\begin{bmatrix} 
\mathbf{p}_{k-1} \\ 
\mathbf{v}_{k-1} 
\end{bmatrix} + \mathbf{w}_{k-1},
\end{equation}
where $\mathbf{p}_k$ and $\mathbf{v}_k$ are the 3D position and velocity vectors at step $k$, $\Delta t$ is the frame delta, and $\mathbf{w}_{k-1}$ is the Gaussian process noise.

\subsection{Keypoint Detection}
We train a YOLOv8-Pose model to jointly detect the racket bounding box and four semantic keypoints representing two orthogonal axes of the racket face (the endpoints of the face normal axis and the lateral axis). Each keypoint is predicted with an associated confidence score. The model takes $640\times640$ pixel crops as input, obtained by cropping regions of interest (ROIs) around the player's hand using real-time player pose estimates. This ROI-guided cropping reduces the search space and enables the use of a compact network without sacrificing detection accuracy.

The model is deployed using TensorRT with FP16 precision, enabling batched inference across all camera views simultaneously. Non-maximum suppression (NMS) \revA{with an IoU threshold of 0.8} is applied to resolve duplicate detections per view.

\subsection{Multi-view Triangulation}
Given 2D keypoint detections from $N$ cameras ($N \in [6, 12]$) with known intrinsic and extrinsic calibrations, we triangulate the racket center to obtain its 3D position. Detections with confidence below \revA{0.7} are discarded, and RANSAC-based outlier rejection ensures robustness against occasional false detections. The use of multiple viewpoints provides $<3$~mm triangulation accuracy and eliminates the depth ambiguity inherent in monocular approaches.

\subsection{Orientation Fitting}
Recovering the full orientation of a near-planar object from 2D projections alone is ill-conditioned from a single view. We exploit multi-view geometry to resolve this ambiguity through a gradient-based optimization that minimizes the reprojection error of two 3D model axis vectors across all observing cameras.

Specifically, let $\mathbf{q} \in SO(3)$ denote the racket orientation parameterized as a unit quaternion. Given the triangulated 3D position $\mathbf{p}$ and detected 2D keypoint axes $\{\mathbf{a}_i^{(k)}\}$ for camera $i$ and axis $k \in \{1,2\}$, we minimize:
\begin{equation}
  E(\mathbf{q}) = \frac{1}{\sum_j w_j} \!\sum_{i=1}^{N} w_i \!\sum_{k=1}^{2} c_i^{(k)} \bigl\| 1 - \hat{\mathbf{a}}_i^{(k)} \!\cdot \pi_i(\mathbf{q}\!\cdot\!\mathbf{m}^{(k)} + \mathbf{p}) \bigr\|
\end{equation}
where $\mathbf{m}^{(k)}$ are the 3D model axis endpoints \revA{(0.15 m from the racket center)}, $\pi_i(\cdot)$ is the normalized projection through camera $i$, $\hat{\mathbf{a}}_i^{(k)}$ is the observed 2D axis direction, $c_i^{(k)}$ is the keypoint confidence weight, and $w_i$ is an adaptive per-view weight that down-weights outlier cameras during optimization.

\revA{Initialized from the previous frame, gradient descent uses $1^\circ$ finite differences, initial step 0.05 (halved on error increase), random restarts after 10 rejected steps, and stops at $E(\mathbf{q})<1.6\times10^{-5}$ or 3500 iterations.} After convergence, we resolve the $180^\circ$ axis ambiguity inherent to planar objects by evaluating all principal-axis flips and selecting the orientation closest to the previous frame's estimate, ensuring temporal consistency.

\subsection{Temporal Filtering}
To further smooth the estimated pose and handle occasional missed detections, we apply a Multiplicative Extended Kalman Filter (MEKF) that jointly estimates the quaternion orientation and angular velocity. The filter uses confidence-based adaptive measurement noise: when detection confidence is low, measurement noise is increased proportionally, allowing the filter to rely more on its motion model. This enables robust tracking even during fast swings where motion blur may degrade detection quality.
\revA{Process noise covariances are $10^{-2}, 10^{-1}, 10^{-2}, 2\times10^{-4}$ (position, velocity, orientation, angular velocity); measurement covariances are $2\times10^{-2}, 10^{-1}$ (position, orientation), scaled by inverse confidence (up to $100\times$). Corrections cap at $13^\circ$, resetting after 10 missed frames.}

\subsection{Latency Analysis}
The racket pose estimation pipeline achieves a latency of approximately \racketLatency{} at 100 Hz frame rate on an NVIDIA RTX A5000 GPU, decomposed as: camera image acquisition ($<$3 ms), batched keypoint detection using TensorRT for all cameras ($\sim$3 ms), and pose estimation: triangulation, orientation fitting and Kalman filtering ($<$2 ms).
\revA{In parallel, ball position (7.5 ms), player pose (8 ms), and GCS spin (3 ms) run, followed by pre-shot prediction (0.48 ms), yielding $<$9 ms end-to-end latency.}



\begin{table}
    \centering
    \caption{Racket pose estimation accuracy \revA{(median error)} evaluated against VIVE tracker ground truth. Our multi-view gradient-based fitting significantly outperforms monocular and SVD baselines in orientation accuracy while maintaining real-time latency.}
    \label{tab:racket_accuracy}
    \begin{tabular}{lccc}
    \toprule
        Method & \makecell{Position\\err [mm]} & \makecell{Orientation\\err [$^\circ$]} & \makecell{Latency\\{[ms]}} \\
        \midrule
         Mono PnP (single view) & 28.4 & 12.6 & \textbf{4.2} \\
         Multi-view SVD & 4.1 & 8.3 & 5.8 \\
         Ours (w/o MEKF) & 3.8 & 4.7 & 7.1 \\
         Ours (full pipeline) & \textbf{3.8} & \textbf{3.2} & 8.0 \\
    \bottomrule
    \end{tabular}
\end{table}

\section{Results}
We first evaluate the quality of the racket pose estimation. Then, we compare the pre-shot prediction models.

\begin{table*}
    \centering
    \caption{\revA{Prediction error (mean $\pm$ std) at 200 ms before contact for seen (session-disjoint) and unseen (player-disjoint) players. Inputs: spin $\omega$ (real-time, Sec.~\ref{sec:abration}), player keypoints $k$, markerless racket position $p$ and orientation $\phi$. Metrics: speed $|v|$, direction $\angle v$, spin magnitude $|\omega|$, spin axis $\angle \omega$, and time-to-contact $t_c$.}}
    \label{tab:preshot_resuts}
    \setlength{\tabcolsep}{2.5pt}
    \revA{%
    \begin{tabular}{l|cccc|ccccc|ccccc}
    \toprule
        \multirow{2}{*}{Method} & \multicolumn{4}{c|}{Input} & \multicolumn{5}{c|}{Seen players ($n$=2238)} & \multicolumn{5}{c}{Unseen players ($n$=269)} \\
        \cmidrule(lr){2-5} \cmidrule(lr){6-10} \cmidrule(lr){11-15}
         & $\omega$ & $k$ & $p$ & $\phi$ & $|v|$ {\scriptsize [m/s]} & $\angle v$ {\scriptsize [$^\circ$]} & $|\omega|$ {\scriptsize [rad/s]} & $\angle \omega$ {\scriptsize [$^\circ$]} & $t_c$ {\scriptsize [ms]} & $|v|$ {\scriptsize [m/s]} & $\angle v$ {\scriptsize [$^\circ$]} & $|\omega|$ {\scriptsize [rad/s]} & $\angle \omega$ {\scriptsize [$^\circ$]} & $t_c$ {\scriptsize [ms]} \\
    \midrule

        Prior &  &  &  &  & 2.55 \scriptsize{$\pm$2.73} & 10.0 \scriptsize{$\pm$6.7} & 311 \scriptsize{$\pm$156} & 87.0 \scriptsize{$\pm$17.5} & 56 \scriptsize{$\pm$67} & 3.86 \scriptsize{$\pm$3.13} & 10.0 \scriptsize{$\pm$7.1} & 323 \scriptsize{$\pm$154} & 89.0 \scriptsize{$\pm$13.8} & 59 \scriptsize{$\pm$36} \\
        LATTE-MV~\cite{etaat2025lattemv} &  & \checkmark &  &  & 2.25 \scriptsize{$\pm$2.26} & 10.3 \scriptsize{$\pm$10.4} & N/A & N/A & N/A & 2.74 \scriptsize{$\pm$2.33} & 7.5 \scriptsize{$\pm$6.6} & N/A & N/A & N/A \\
    \midrule
        LATTE-PETTS &  & \checkmark &  &  & 1.71 \scriptsize{$\pm$1.93} & 6.7 \scriptsize{$\pm$6.9} & N/A & N/A & N/A & 2.37 \scriptsize{$\pm$2.09} & 6.4 \scriptsize{$\pm$5.6} & N/A & N/A & N/A \\
        Ours & \checkmark & \checkmark & \checkmark & \checkmark & \textbf{0.94} \scriptsize{$\pm$1.18} & \textbf{4.8} \scriptsize{$\pm$3.7} & \textbf{88} \scriptsize{$\pm$85} & \textbf{22.7} \scriptsize{$\pm$28.3} & \textbf{24} \scriptsize{$\pm$20} & \textbf{1.40} \scriptsize{$\pm$1.33} & \textbf{5.0} \scriptsize{$\pm$3.9} & \textbf{100} \scriptsize{$\pm$76} & \textbf{22.7} \scriptsize{$\pm$28.5} & 26 \scriptsize{$\pm$20} \\
    \midrule
        \multicolumn{1}{l|}{\cone - player} & \checkmark &  & \checkmark & \checkmark & 1.04 \scriptsize{$\pm$1.19} & 5.1 \scriptsize{$\pm$3.7} & 111 \scriptsize{$\pm$108} & 33.7 \scriptsize{$\pm$39.8} & 31 \scriptsize{$\pm$24} & \textbf{1.40} \scriptsize{$\pm$1.36} & 5.5 \scriptsize{$\pm$4.0} & 111 \scriptsize{$\pm$98} & 27.6 \scriptsize{$\pm$30.4} & \textbf{25} \scriptsize{$\pm$20} \\
        \multicolumn{1}{l|}{\ctwo - racket} & \checkmark & \checkmark &  &  & 1.39 \scriptsize{$\pm$1.59} & 6.0 \scriptsize{$\pm$4.3} & 177 \scriptsize{$\pm$137} & 76.4 \scriptsize{$\pm$43.3} & 102 \scriptsize{$\pm$69} & 1.82 \scriptsize{$\pm$1.70} & 5.8 \scriptsize{$\pm$4.3} & 179 \scriptsize{$\pm$138} & 66.5 \scriptsize{$\pm$40.9} & 99 \scriptsize{$\pm$65} \\
        \multicolumn{1}{l|}{\cthree - player - ori} & \checkmark &  & \checkmark &  & 1.37 \scriptsize{$\pm$1.46} & 5.9 \scriptsize{$\pm$4.3} & 113 \scriptsize{$\pm$107} & 39.2 \scriptsize{$\pm$43.8} & 46 \scriptsize{$\pm$31} & 1.74 \scriptsize{$\pm$1.52} & 5.5 \scriptsize{$\pm$4.3} & 107 \scriptsize{$\pm$89} & 28.2 \scriptsize{$\pm$34.4} & 70 \scriptsize{$\pm$29} \\
        \multicolumn{1}{l|}{\cfour - racket - spin} &  & \checkmark &  &  & 1.46 \scriptsize{$\pm$1.42} & 6.1 \scriptsize{$\pm$4.4} & 184 \scriptsize{$\pm$145} & 85.6 \scriptsize{$\pm$56.0} & 46 \scriptsize{$\pm$32} & 1.66 \scriptsize{$\pm$1.39} & 5.8 \scriptsize{$\pm$4.6} & 200 \scriptsize{$\pm$129} & 67.3 \scriptsize{$\pm$56.3} & 42 \scriptsize{$\pm$33} \\
    \bottomrule
    \end{tabular}%
    }
\end{table*}

\begin{table}
    \centering
    \caption{\revA{Mean velocity error per setup (seen players, 200 ms before contact). Racket pose uses VIVE in Setup A and our markerless pipeline in Setups B and C.}}
    \label{tab:setups}
    \setlength{\tabcolsep}{2.5pt}
    \revA{%
    \begin{tabular}{l|cc|cc|cc}
    \toprule
        \multirow{2}{*}{Method} & \multicolumn{2}{c|}{Setup A ($n$=240)} & \multicolumn{2}{c|}{Setup B ($n$=91)} & \multicolumn{2}{c}{Setup C ($n$=2147)} \\
        \cmidrule(lr){2-3} \cmidrule(lr){4-5} \cmidrule(lr){6-7}
         & $|v|$ {\scriptsize [m/s]} & $\angle v$ {\scriptsize [$^\circ$]} & $|v|$ {\scriptsize [m/s]} & $\angle v$ {\scriptsize [$^\circ$]} & $|v|$ {\scriptsize [m/s]} & $\angle v$   {\scriptsize [$^\circ$]} \\
    \midrule
        Prior & 3.02 & 14.9 & 3.12 & 12.3 & 2.52 & 9.9 \\
        LATTE-MV~\cite{etaat2025lattemv} & 2.98 & 13.9 & 2.61 & 7.1 & 2.24 & 10.5 \\
    \midrule
        LATTE-PETTS & 2.58 & 13.9 & 2.20 & 11.7 & 1.68 & 6.5 \\

        Ours & \textbf{1.52} & \textbf{6.8} & \textbf{1.60} & \textbf{6.1} & \textbf{0.92} & \textbf{4.8} \\
    \bottomrule
    \end{tabular}%
    }
\end{table}

\begin{figure}[t]
    \centering
    \includegraphics[width=0.9\linewidth]{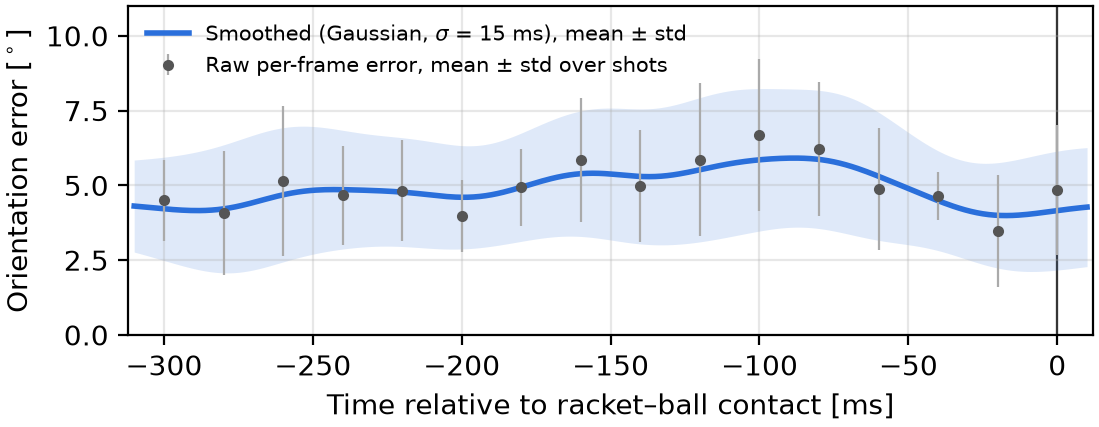}
    \caption{\revA{Raw per-frame racket orientation error versus time-to-contact in \textit{Setup B} games (mean $\pm$ std across shots).}}
    \label{fig:racket_err_vs_t2c}
\end{figure}

\subsection{Racket pose estimation accuracy}
\label{sec:racket_eval}
\subsubsection{Setup} We evaluate our markerless racket pose estimator against the pre-calibrated, time-synchronized VIVE tracker reference (Sec.~\ref{sec:datacollection}) \revA{on two sets: (1) a separate \textit{Setup C} demo session (outside Sec.~\ref{sec:datacollection} games), with 9{,}000 frames of varied strokes (forehand/backhand, top/backspin) by one player using one tracker-mounted racket on four racket cameras; and (2) 21 \textit{Setup B} games (four players, two tracker-mounted rackets) with both VIVE and image-based poses.} We report 3D Euclidean position error and $SO(3)$ geodesic orientation error, and compare against monocular PnP (4 keypoints, single view) and multi-view triangulation with SVD orientation fitting (without iterative refinement).

\subsubsection{Results} Table~\ref{tab:racket_accuracy} compares pose accuracy \revA{on the demonstration data}. Our method achieves a median error of 3.8~mm in position and $3.2^\circ$ in orientation, \revA{outperforming} monocular PnP (28.4~mm, $12.6^\circ$) and multi-view SVD ($8.3^\circ$). Confidence-weighted iterative fitting resolves the near-planar ambiguity that limits SVD, and the MEKF reduces orientation jitter by 32\% with $<$1~ms overhead.
\revA{In \textit{Setup B} games (Fig.~\ref{fig:racket_err_vs_t2c}), raw per-frame mean orientation error stays at $4.0$--$5.1^\circ$ up to 180~ms before contact (where prediction matters) and rises modestly around 120--40~ms due to high swing angular velocity and motion blur; the raw failure (no-estimate) rate is 26.9\% ($\sim$73~Hz effective rate).}

\subsection{Pre-shot prediction accuracy}
\subsubsection{Setup}
\label{sec:abration}
We train the model for \revA{400} epochs with a batch size of 64 and a learning rate of $1\times10^{-4}$ using the AdamW optimizer. Loss weights are $(\alpha_x, \alpha_v, \alpha_\omega, \alpha_{t_C})=(0.01, 0.1, 0.0005, 0.01)$ \revA{with window $L=4$ at 100 Hz (40 ms context). Missing ball positions} are linearly interpolated; \revA{racket and player poses are smoothed via per-dimension 2nd-order polynomial fits, causally at test time.}
When player keypoints are not available, we feed a learnable embedding to the model to indicate the absence of player pose information.
\revA{To test unseen-player generalization, all rallies of three held-out \textit{Setup C} players (pro female, elite male, elite female) form the unseen-player test set; remaining players are split at session level (70:10:20) into train/val/seen-test sets (7364, 1161, 2063, and 253 rallies; no session spans splits). Unless noted, markerless racket pose is used for training and testing.}
In Table~\ref{tab:preshot_resuts}, we use data from \textit{Setups B} and \textit{C} because they enjoy larger courts, which allow players to play more competitively. The results in \textit{Setup A} with the VIVE-based racket pose are reported in Table~\ref{tab:setups}. 
\revA{Models train on offline full-flight spin annotations and test on real-time spin estimates (Sec.~\ref{sec:net_arch}). In \textit{Setup C}, all inputs (triangulated ball, GCS spin, markerless racket, player pose) come from the deployed real-time perception pipeline, evaluating it end to end.}
As evaluation metrics, we consider the velocity magnitude error $|\|v^{\mathrm{prc}}\|_2-\|\hat{v}^{\mathrm{prc}}\|_2|$, velocity angle error in the horizontal plane $\arccos(S_c(v^{\mathrm{prc}}_{x,y}, \hat{v}^{\mathrm{prc}}_{x,y}))$, where $S_c$ denotes cosine similarity, spin magnitude error $|\|\omega^{\mathrm{prc}}\|_2-\|\hat{\omega}^{\mathrm{prc}}\|_2|$, spin axis error $\arccos(S_c(\omega^{\mathrm{prc}}, \hat{\omega}^{\mathrm{prc}}))$, position error at 100 ms after the bounce $\|x^b_{100} - \hat{x}^b_{100}\|_2$, and time-to-contact prediction error $|t_c-\hat{t}_c|$. 
We consider \revA{three} baselines:
\begin{itemize}
\item Prior: the average post-contact ball state $(\bar{x}^{\mathrm{prc}}, \bar{v}^{\mathrm{prc}}, \bar{\omega}^{\mathrm{prc}})$ is used as the prediction, serving as a lower-bound baseline.
\item LATTE-MV \cite{etaat2025lattemv}: We provide the pre-trained LATTE-MV model with the same high-quality ball positions and player keypoints from our multi-camera system with a context length of 280 ms at 30 fps as the model expects. The post-contact ball state is extracted from the autoregressively predicted trajectory by detecting the change in ball flight direction. 
\item \revA{LATTE-PETTS: LATTE-MV fine-tuned on \datasetacr{} with its original recipe to quantify our data's benefit over monocular video (training from scratch slightly underperformed fine-tuning).}
\end{itemize}
\begin{figure}[t]
    \centering
    \includegraphics[width=\linewidth]{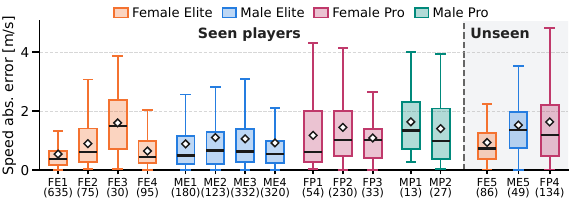}
    \caption{\revA{Per-player speed absolute error of Ours in \textit{Setup C} (200 ms before contact, real-time inputs). Shot counts $n$ are shown in parentheses. Boxes denote the interquartile range (IQR) with median bars, whiskers extend to $1.5\times$IQR (fliers omitted), and white diamonds mark per-player means.}}
    \label{fig:per_player}
\end{figure}

\subsubsection{Comparison of models}
\label{sec:comparison}
Table \ref{tab:preshot_resuts} compares the accuracy of the prediction.
\revA{Our model achieves 0.94 m/s (seen) and 1.40 m/s (unseen) speed error 200 ms before contact, vs.\ 2.25/2.74 m/s for LATTE-MV~\cite{etaat2025lattemv} and 1.71/2.37 m/s for LATTE-PETTS, with angle errors of $4.8^\circ$/$5.0^\circ$ (about half of Prior).  Method rankings hold on unseen players.}
The large performance gap between LATTE-MV and the proposed method is likely due to the fact that LATTE-MV is trained on data reconstructed from monocular video \revA{(MV)}. 
As reconstruction of 3D positions from \revA{MV} is an underdetermined and highly challenging problem, the reconstruction can be noisy. As a result, the model cannot rely on fine-grained details and learns to use only coarse information, which limits performance even when more accurate ball and player positions are provided.
\revA{Fine-tuning LATTE-MV on \datasetacr{} cuts speed error by 24\% (seen) and 14\% (unseen), confirming our accurate data's benefit.}

\revA{Table~\ref{tab:setups} shows our model achieves the lowest error across all setups, including markerless \textit{Setups B} and \textit{C}. 
To see the effect of racket pose source, we also compared the prediction accuracy on 219 held-out \textit{Setup B} shots (seen players) with both VIVE and image-based estimates. Switching to VIVE lowers speed error only from 1.08 to 0.97 m/s and changes angle, spin magnitude, and bounce position errors by $\le$2\%, confirming robustness to the pose source.}

\revA{Fig.~\ref{fig:per_player} breaks down speed MAE per player in \textit{Setup C}. Across the 13 seen players, per-player MAE ranges from 0.55 to 1.64 m/s, and all three unseen players fall within this same range, confirming generalization beyond training opponents. Professional players exhibit higher errors and wider spread than elite players, probably due to faster, more deceptive strokes and fewer training sessions per pro player, whereas male and female players show broadly comparable distributions within each tier.}

We also conducted an ablation study to understand the contribution of each input component by excluding some of the input information and training variant models.
\revA{Excluding player pose \cone{} mainly degrades spin (magnitude error 88$\to$111 rad/s seen, 100$\to$111 unseen) with little speed change,} suggesting that the player
pose provides complementary information to the racket pose. 
However, when we exclude the racket data \ctwo, \revA{accuracy drops more severely across all metrics}, indicating that the model relies more heavily on racket pose information. To understand the importance of estimating the racket orientation, we also trained \revA{a model that excludes} racket orientation while keeping the racket position \cthree.
\revA{\cthree{} matches \ctwo{} in speed but lowers spin and timing errors, showing racket position $p$ aids spin and timing more than player pose $k$; comparing \cone{} and \cthree{} confirms that fine-grained racket orientation substantially improves performance.}
\revA{With LATTE-MV's inputs only (ball and player keypoints, \cfour), our model reaches 1.46/1.66 m/s; adding racket pose and spin cuts error by 35\% and 16\%.}

\begin{figure}
    \centering
    \includegraphics[width=0.95\linewidth]{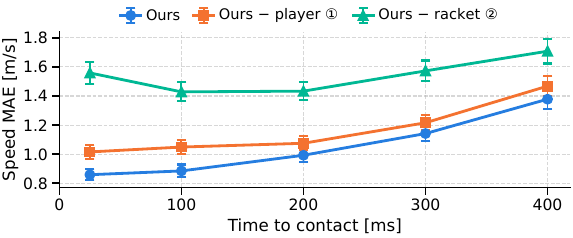}
    \caption{\revA{Speed MAE vs.\ time-to-contact (mean and 95\% CI).}}
    \label{fig:pred_time}
\end{figure}

\subsubsection{Prediction time vs prediction accuracy}
\leavevmode\revA{Fig.~\ref{fig:pred_time}} shows the relationship between the speed prediction error and the time to contact. We observe a natural trend of decreasing error as the prediction is made closer to the time of contact.
\revA{With racket inputs (Ours, \cone), error decreases until $\sim$100 ms before contact then plateaus; without racket pose (\ctwo), error stalls at 200 ms and remains 0.3--0.7 m/s higher, showing racket motion carries outgoing-ball cues beyond ball and player pose.}

\begin{figure}
    \centering
    \includegraphics[width=\linewidth]{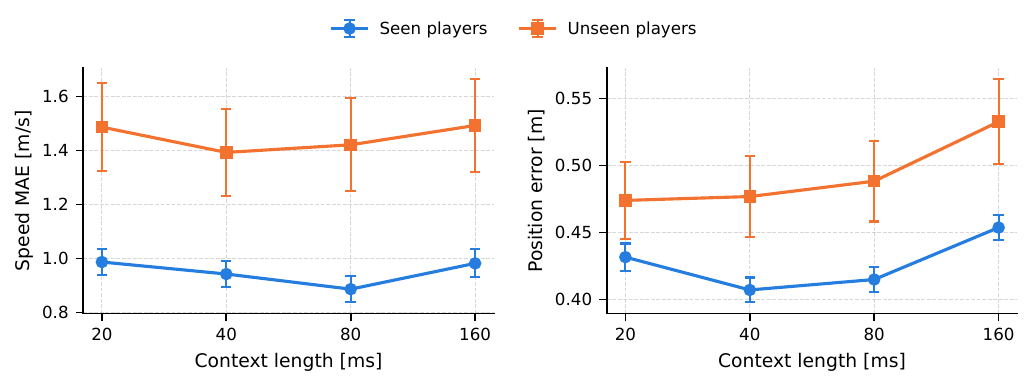}
    \caption{\revA{Speed MAE (shots common to all models) and position error vs.\ context length (200 ms before contact, mean and 95\% CI).}}
    \label{fig:context_len}
\end{figure}

\subsubsection{Context length}
\leavevmode To investigate the effect of context length, \revA{we compare $L\in\{2, 4, 8, 16\}$ (20, 40, 80, 160 ms; Fig.~\ref{fig:context_len}). The 40 ms context gives the lowest unseen-player speed error and on-par position error (differences within 95\% CIs). Extending to 80 ms slightly lowers seen-player speed error (0.89 vs.\ 0.94 m/s) with similar position error, suggesting partial player-specific fitting. Both 20 ms (insufficient history) and 160 ms (overfitting from higher dimensionality) degrade accuracy; hence we use 40 ms.}

\subsection{Real-world deployment \revA{and anticipatory control}}
We deployed the whole pipeline including player pose estimation, racket pose estimation, and pre-shot prediction in a professional player versus robot match \revA{in \textit{Setup C} (real-time inputs, Sec.~\ref{sec:datacollection}, \ref{sec:abration}), streaming predictions to the robot over ROS~2 alongside the existing match policy~\cite{Durr2026ace} (which does not yet act on them)}. The video is available in the supplemental material.

\revA{To quantify the benefit of the prediction for robot control, we follow LATTE-MV's~\cite{etaat2025lattemv} MuJoCo evaluation using a gantry-mounted KUKA arm and a model-independent blocking controller targeting the opponent's half center (see~\cite{etaat2025lattemv}). At 200 ms before contact, the robot pre-positions toward each model's predicted hitting pose, shrunk toward the central pose ($\lambda{=}0.5$), and switches 200 ms after contact (accounting for perception/reaction latency) to the true ball-state pose. \textit{No anticipation} waits at the central pose; \textit{Oracle} pre-positions at the true pose (upper bound). We replay the \textit{Setup C} test shots of Table~\ref{tab:preshot_resuts} with the same real-time inputs; MuJoCo takes over 100 ms after contact, excluding shots slower than 5 m/s. A shot is \textit{hit} upon racket contact and \textit{returned} if it first lands on the opponent's half.

In Table~\ref{tab:control}, Ours achieves the highest hit and return rates for both seen (70.2\%/59.8\%) and unseen (57.6\%/45.8\%) players---improving hit/return rates over \textit{No anticipation} by 9.6/6.5 and 18.2/11.9 points, vs. at most 0.8 (seen) and 6.8 (unseen) points for Ball-only (using ball position only) and LATTE-MV. Fine-tuning on \datasetacr{} (LATTE-PETTS) raises seen-player returns to 58.1\% while leaving unseen-player rates largely unchanged. Qualitative comparisons of representative simulated shots are included in the supplemental video.}

\begin{table}
    \centering
    \caption{\revA{Simulated robot hit and return rates [\%] (prediction 200 ms before contact; true ball state available 200 ms after).}}
    \label{tab:control}
    \revA{%
    \begin{tabular}{l|cc|cc}
    \toprule
        \multirow{2}{*}{Method} & \multicolumn{2}{c|}{Seen \scriptsize{($n$=1936)}} & \multicolumn{2}{c}{Unseen \scriptsize{($n$=236)}} \\
        \cmidrule(lr){2-3} \cmidrule(lr){4-5}
         & Hit [\%] & Return [\%] & Hit [\%] & Return [\%] \\
    \midrule
        No anticipation & 60.7 & 53.3 & 39.4 & 33.9 \\
        LATTE-MV~\cite{etaat2025lattemv} & 62.8 & 53.6 & 50.8 & 40.7 \\
    \midrule
        LATTE-PETTS & 67.7 & 58.1 & 50.0 & 39.0 \\
        Ours & \textbf{70.2} & \textbf{59.8} & \textbf{57.6} & \textbf{45.8} \\
        Ball-only & 64.3 & 54.1 & 49.2 & 40.7 \\
    \midrule
        Oracle & 89.6 & 72.3 & 89.4 & 64.0 \\
    \bottomrule
    \end{tabular}%
    }
\end{table}

\section{Conclusions}
\addtolength{\textheight}{-1.0cm}
We present a pre-shot prediction framework for anticipating the next opponent shot in robot table tennis by leveraging fine-grained information of ball position, spin, 6DoF racket pose, and player pose, addressing key limitations of prior approaches that rely on coarse, noisy observations from monocular video. To this end, we introduced a real-time, markerless racket pose estimation method. To enable the data-driven framework for robot table tennis, we collected a large-scale game dataset of elite and professional players using $6$--$15$ cameras to obtain high-fidelity game states including ball position, angular velocity, racket pose, and player pose. The dataset may be useful for a broad range of research topics including physics modeling, game analysis, player behavior modeling, human motion modeling, and more.
Experimental results validate that the fine-grained information significantly improves the prediction accuracy, outperforming the state-of-the-art baselines that use coarser information.
\revA{The simulated anticipatory robot control experiment further confirms that our pre-shot prediction using fine-grained observations improves the robot's return rate, outperforming all baselines. In addition, the proposed prediction framework was deployed in real time in a real-world robot table tennis match.}








{
    \bibliographystyle{IEEEtran}
    \bibliography{preshot}
}
\end{document}